\PassOptionsToPackage{table}{xcolor}
\documentclass{fairmeta}
\usepackage{amsmath,amssymb,array}

\definecolor{marine}{HTML}{1C4769}
\definecolor{fog}{HTML}{EEF3F7}
\newfontfamily\sdBibFamily{lmroman9-regular.otf}[
  ItalicFont=lmroman9-italic.otf,BoldFont=lmroman9-bold.otf,
  Ligatures=TeX,LetterSpace=0.6]

\AfterEndEnvironment{thebibliography}{\clearpage}
\AtBeginDocument{\setlength{\parskip}{4pt plus 1pt minus 1pt}}
\titlespacing*{\section}{0pt}{13pt plus 3pt minus 2pt}{6pt plus 2pt minus 1pt}
\titlespacing*{\subsection}{0pt}{10pt plus 2pt minus 2pt}{5pt plus 1pt minus 1pt}
\newcommand{\StageDraftTitleFirst}{StageDraft: A Stage-Wise Planning-Guided}
\newcommand{\StageDraftTitleSecond}{2D Drafting Framework for Physical Video Generation}
\newcommand{\StageDraftFullTitle}{\StageDraftTitleFirst\space\StageDraftTitleSecond}
\hypersetup{pdftitle={\StageDraftFullTitle},pdfauthor={Shuhuai Wang, Jingtong Zhao, Jiang Liu, Han Fang, Zhiyu Lin, Ruizhi Chen, Hao Sun}}
\usepackage[plain]{algorithm}
\usepackage[noend]{algpseudocode}
\floatstyle{plaintop}
\restylefloat{algorithm}
\floatname{algorithm}{Algorithm}
\newfontfamily\sdReelFont{texgyretermes-regular.otf}[
  BoldFont=texgyretermes-bold.otf,ItalicFont=texgyretermes-italic.otf,
  BoldItalicFont=texgyretermes-bolditalic.otf]
\DeclareCaptionFormat{sdreelcaption}{{\sdReelFont\bfseries #1~#2}\enspace{\sdReelFont #3}}

\title{\resizebox{.995\linewidth}{!}{\shortstack[l]{\StageDraftTitleFirst\\\StageDraftTitleSecond}}}

\author[1,2,*]{Shuhuai Wang}
\author[1,2,*]{Jingtong Zhao}
\author[1,3]{Jiang Liu}
\author[1]{Han Fang}
\author[1]{Zhiyu Lin}
\author[1,\dagger]{Ruizhi Chen}
\author[1,\dagger]{Hao Sun}

\affiliation[1]{Xingchen AGI Lab, China Telecom Artificial Intelligence Technology (Beijing) Co., Ltd.}
\affiliation[2]{Beijing University of Posts and Telecommunications}
\affiliation[3]{Xi'an Jiaotong University}

\contribution[*]{\,Equal contribution\qquad $^{\dagger}$\,Corresponding authors}

\metadata[Contact]{Ruizhi Chen (\email{chenrzh1992@gmail.com}), Hao Sun (\email{sun.010@163.com})}
\metadata[Project]{\url{https://wang-shuhuai.github.io/StageDraft/}}
\metadata[Code]{\url{https://github.com/Wang-Shuhuai/StageDraft}}
\abstract{Physical video generation aims to depict how objects interact and how those interactions change their motion or state. Even when motion looks plausible, poor framing or brief occlusion can hide the onset of contact or deformation. We propose StageDraft, a 2D draft-guided framework that makes physical events easier to observe. In image-plane spatial planning, we ask a language model to draw the subject and its reference from a fixed view that keeps the interaction visible. Stage-wise event planning infers the response from the prompt and describes the initial state, interaction, and outcome. The model generates the drawing program and descriptions together. Both use the same subject, reference object, and event sequence, so we can check each stage of the draft against its description. Our observability-guided compensation module compares sampled frames with these descriptions. It preserves more contour detail during harder-to-see stages while keeping the mean weight fixed and adds framing or timing cues as needed. The frozen MiniMax-H3 model generates the full video from the adjusted draft and prompt in one pass. Extensive experiments on two benchmarks demonstrate the effectiveness of StageDraft for physical video generation. StageDraft achieves a pass rate of 91.64\% on the VBench-2.0 physics subset and scores 0.80 on PhyGenBench.}

\begin{document}
\maketitle

\section{Introduction}
Video diffusion models can generate realistic scenes and fluid motion from short prompts~\citep{imagenvideo,lumiere,cog,hunyuan,wan}. As visual quality improves, researchers increasingly ask whether objects behave as physical laws predict~\citep{world,motamed,videophy}. In physical video generation, the evidence needed to judge an interaction often appears in only a few frames. Hidden contact or a fleeting deformation can obscure when and where a change begins.

Trajectory-guided methods specify an object's position over time~\citep{drag,motion,traj}. A path can show how far an object moves but rarely captures how another object deforms on contact. Scene programs can represent both objects and their interaction. GPT4Motion uses scripts to run a physics engine~\citep{gptmotion}, while VideoCoCo and Video-Coder render 3D scenes into draft videos to guide generation~\citep{coco,wang}. Camera position, orientation, and field of view~\citep{camera,composition,occlusion} then determine which objects overlap in the image and which actions fall outside the frame.

\begin{figure}[!htbp]
\centering
\includegraphics[width=\linewidth]{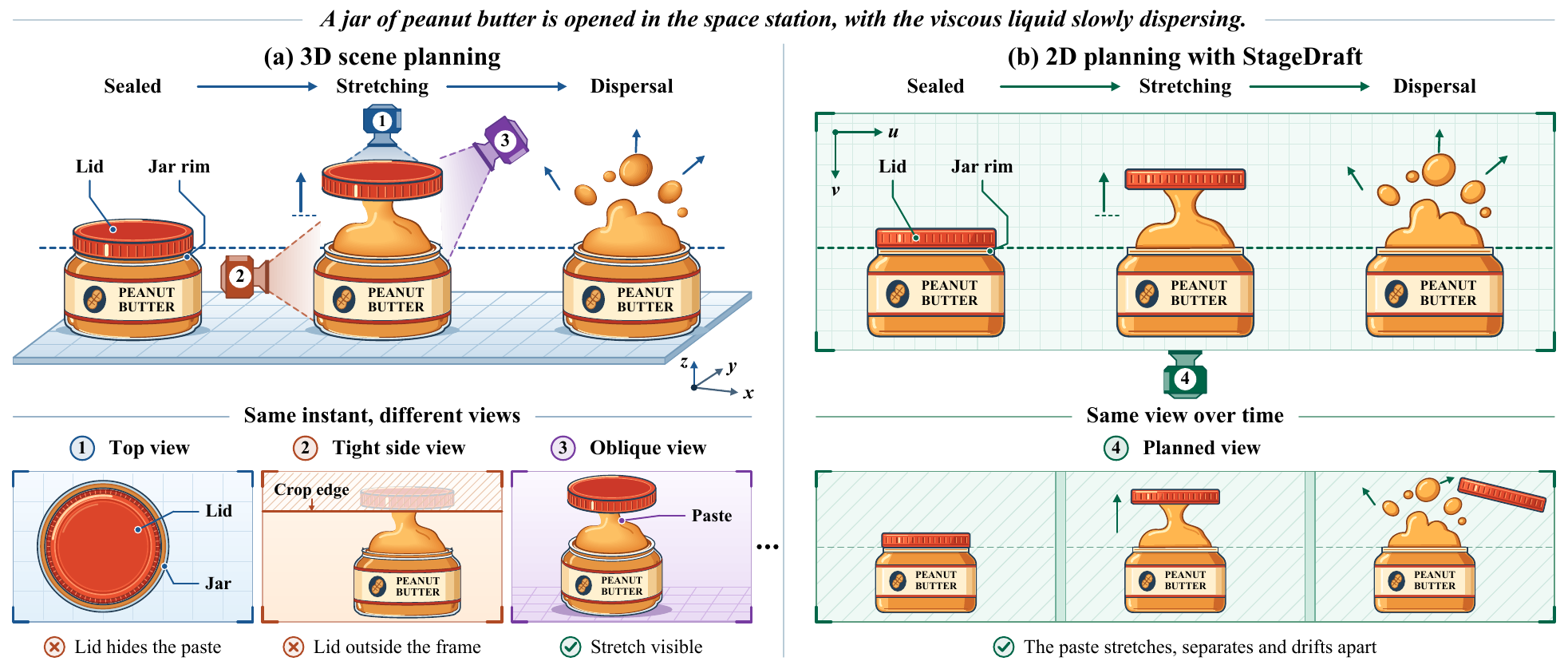}
\caption{Both plans depict the same three stages of opening a jar of peanut butter. The drawings below (a) show one instant from three viewpoints. The lid hides the point of attachment from above (1), a tight side view crops out the lid (2), and an oblique view reveals the stretch (3). Below (b), the rim stays in place as the event unfolds in one fixed view (4).}
\label{fig:mot}
\end{figure}

Figure~\ref{fig:mot} shows two plans for opening a jar of peanut butter aboard a space station. In both, the paste stretches as the lid rises, then separates into drifting blobs. In Figure~\ref{fig:mot}(a), the lid hides the point of attachment from above. A tight side view crops out the lid. An oblique view shows the paste stretching between the lid and rim. We call the ease of recognizing an interaction and its consequences \emph{physical event observability}. StageDraft plans the shot directly in 2D (Figure~\ref{fig:mot}(b)). The rim stays in view as a reference, with room above it for the lid to rise and the blobs to drift apart.

These observations motivate StageDraft (Figure~\ref{fig:method}), a 2D draft-guided framework for improving the observability of physical events. Given a prompt, a language model writes a drawing program and three stage descriptions in a single response. In \emph{image-plane spatial planning}, we ask the model to use a fixed viewpoint, keep the setting recognizable, and leave the interaction unobstructed. The program draws the subject and its reference together to show their relative motion and local deformation. To judge whether these changes fit the prompt, we also need to know how the subject should respond under the stated conditions. We use \emph{stage-wise event planning} to infer this response for the same pair of objects. The initial state establishes a baseline, the interaction description explains how the action changes the subject's state, and the outcome identifies lasting changes or continuing motion. These descriptions guide generation and let us check how clearly the draft depicts each stage. Since a single frame can miss a brief contact, \emph{observability-guided compensation} compares frames sampled at multiple times with all three descriptions and checks whether neighboring frames agree. It preserves more contour detail during less visible stages while keeping the mean contour weight fixed across the clip. If visual support is weak or the anchor frame and its neighbors disagree, it adds a framing or timing cue to the corresponding description. The frozen MiniMax-H3 model generates the full video in one pass from the adjusted draft and prompt. Our main contributions are as follows.

\begin{itemize}
\setlength{\itemsep}{2pt}
\setlength{\parsep}{0pt}
\item We propose StageDraft, a 2D draft-guided framework for physical video generation. The framework aims to make physical interactions easier to recognize when poor framing, partial occlusion, or brief contact obscures how objects respond.
\item We design three complementary modules. Image-plane spatial planning guides the language model to draw the subject and its reference from a fixed viewpoint that keeps the interaction visible. Stage-wise event planning infers how objects respond under the given conditions and links the action to its outcome through descriptions of the initial state, interaction, and final state. Observability-guided compensation compares draft frames with these descriptions to identify stages that are hard to see. It preserves more contour detail at those stages and adds framing or timing cues as needed.
\item We evaluate StageDraft through quantitative comparisons and qualitative analysis on two benchmarks. With MiniMax-H3, StageDraft achieves a pass rate of 91.64\% on the VBench-2.0 physics subset and a score of 0.80 on PhyGenBench. These results demonstrate the effectiveness of StageDraft for physical video generation.
\end{itemize}

\section{Related work}
\subsection{Video generation}

Video generation requires detail within frames and coherent motion across them. \citet{vdm} introduced temporal attention into an image diffusion model and explored joint training on images and videos. Imagen Video cascades spatial and temporal super-resolution models to improve detail and frame rate~\citep{imagenvideo}. The base model in Lumiere processes the entire clip at multiple spatiotemporal scales in each denoising step~\citep{lumiere}. Latent diffusion reduces the cost of modeling video. Stable Video Diffusion studies image pretraining, video pretraining, and fine-tuning on high-quality clips~\citep{svd}. CogVideoX and Wan compress both space and time with video autoencoders, shortening the sequence processed by the diffusion model~\citep{cog,wan}.

To keep an interaction visible, we must also consider how the subject and camera move. MotionCtrl controls them separately using object trajectories and camera poses~\citep{motion}. CameraCtrl encodes camera paths to guide video diffusion~\citep{camctrl}. CineMaster converts 3D boxes and camera paths into controls including depth maps, object labels, and camera trajectories~\citep{cinemaster}. In the image plane, LVD predicts time-varying boxes from text to guide cross-attention between object names and image regions~\citep{lvd}. Sketches can also specify object boundaries. SparseCtrl encodes sketches, depth maps, or RGB images at selected frames~\citep{sparsectrl}. SketchVideo propagates guidance from one or two sketches through inter-frame attention~\citep{sketchvideo}. SketchVerify moves objects from a reference image along candidate paths and ranks the resulting video sketches by instruction alignment and motion coherence~\citep{sketchverify}. StageDraft generates a drawing program from text to show how object contours change around contact in a continuous sequence of frames.

\subsection{Physical video generation}

A video can depict the requested action yet show an implausible response. VideoPhy separately evaluates prompt adherence and physical commonsense in interactions involving solids and fluids~\citep{videophy}. PhyGenBench covers 27 laws across four domains. Its evaluator, PhyGenEval, checks for key phenomena, verifies event order, and assesses overall naturalness~\citep{meng}. VBench-2.0 evaluates geometry and state changes, including mechanical, thermal, and material transformations~\citep{vbench}. PhyT2V revises prompts using physical rules and discrepancies between the prompt and a caption of the generated video~\citep{phyt2v}. WISA adds physical descriptions to the text, selects attention experts by category, and encodes numerical properties separately~\citep{wisa}. VideoREPA fine-tunes a generator to match a video encoder's pairwise feature similarities within and across frames~\citep{videorepa}.

Given an image, PhysGen simulates rigid bodies in the image plane and refines the frames with video diffusion~\citep{physgen}. PhysMotion reconstructs a 3D scene and models elastoplastic deformation with the material point method~\citep{physmot}. OrthoPhys jointly generates foreground motion from four orthogonal views to guide full-scene synthesis~\citep{orthophys}. With text alone, the scene and its motion must also be inferred. VideoCoCo renders a draft in Blender and refines it with a video editor~\citep{coco}. Video-Coder trains an agent to program 3D scenes, rewarding successful execution and agreement of the output video with the prompt and a reference video~\citep{wang}. DominoPlanner computes dependent events with code tools and verifies the plan before generation~\citep{dominoplanner}. To control event timing, PhysVid aligns local descriptions with segments through chunk-aware cross-attention alongside global guidance~\citep{physvid}. K2V infers key states and guides transitions with timestamped keyframes~\citep{k2v}. STEP plans from recent frames and resamples a clip if verification fails~\citep{stepvideo}. StageDraft compares draft frames with three stage descriptions before generation to adjust contour detail and add framing or timing cues as needed.

\section{Method}\label{sec:pipeline}
\subsection{Overview}\label{sec:overview}

\begin{figure}[!htbp]
\centering
\includegraphics[width=\linewidth]{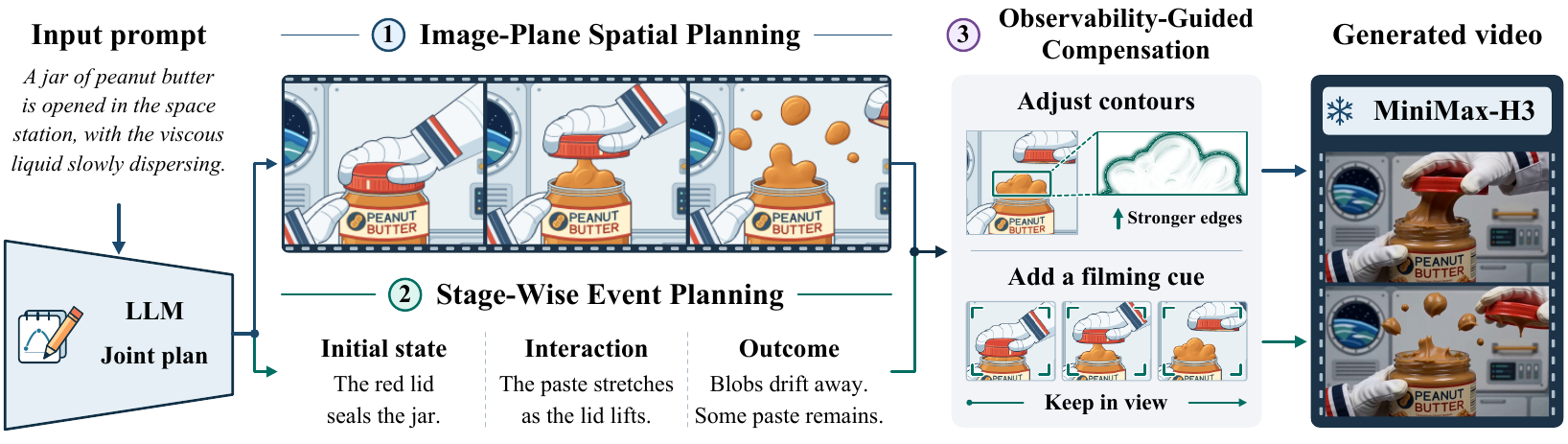}
\caption{StageDraft overview. The language model jointly plans (1) the spatial layout and (2) the event stages. The draft and descriptions share the same subject, reference object, and sequence of events. (3) Observability-guided compensation adjusts contour weights and adds filming cues as needed. The inset magnifies a detail, but each weight applies to a full frame.}
\label{fig:method}
\end{figure}

StageDraft plans where an interaction takes place in the frame and how it unfolds over time (Figure~\ref{fig:method}). Given an English prompt $x$ and a shared planning instruction $Q$, a language model generates a 2D drawing program $\phi$ and three descriptions $C=(c_1,c_2,c_3)$ in a single response. It records any necessary assumptions $a$ for inspection only.
\[
  (\phi,C,a)=\operatorname{Plan}(Q,x),\qquad
  (D,T)=\operatorname{Compensate}(\phi,C,x,P),\qquad
  Y=G_\theta(D,T;z).
\]
The program depicts relative motion, and the descriptions specify what should be visible at each stage. The compensation module compares draft frames with these descriptions to adjust contour detail in the draft video $D$. It also adds filming cues as needed and combines the revised descriptions with $x$ and a shared realism instruction $P$ to form the full prompt $T$. Given $D$ and $T$, the frozen generator $G_\theta$ samples the entire video $Y$ from noise $z$ in one pass.

\begingroup
\setlength{\abovedisplayskip}{6pt plus 1pt minus 1pt}
\setlength{\belowdisplayskip}{6pt plus 1pt minus 1pt}

\subsection{Image-Plane Spatial Planning}\label{sec:planning}

A consistent visual reference makes it easier to compare an object's position and shape across frames. We ask the language model to draw the scene from a fixed viewpoint, show the subject and its reference together, and keep the parts involved in the action unobstructed. The instruction also calls for simple colors and enough environmental detail to make the setting recognizable.

The language model expresses the layout and motion in a self-contained Python function, \texttt{draw(t)}. Given normalized time $t$, the function draws a complete image on a canvas of width $W$ and height $H$. It draws the subject, its reference, and the background together, so the program determines their shapes, positions, and overlap. We denote this function by $\phi$ and evaluate it at $K$ uniformly spaced times, including both endpoints, to obtain raw draft frames $I_k$.
\begin{equation}
 t_k=\frac{k}{K-1},\qquad I_k=\phi(t_k)\in\{0,\ldots,255\}^{H\times W\times 3},
 \qquad k=0,\ldots,K-1.
 \label{eq:sample}
\end{equation}

We check the dimensions, channel count, and data type of all $K=120$ frames. Each frame must be an 8-bit RGB image with $W=960$ and $H=540$. Only a subset of these frames enters the image--text check. Let $\mathcal W$ denote the sampled indices and $\mathcal R$ the downsampling operation. The preview images are
\begin{equation}
 J_k=\mathcal R(I_k),\qquad k\in\mathcal W,\qquad |\mathcal W|=13.
 \label{eq:preview}
\end{equation}
We reject the drawing if all 13 previews are identical. Otherwise, we use the previews for stage matching and adjust contour detail on all $K$ frames at the original drawing resolution.

\subsection{Stage-Wise Event Planning}\label{sec:event}

The drawing program determines what changes in the image. To check those changes before generation, we need to specify what acts on the subject and how it should respond under the stated conditions. In the same response as the drawing program, we ask the language model for three self-contained English sentences. All three use the same subject name and visual reference so they can be compared with the same set of frames.

The initial sentence $c_1$ establishes the starting relationship between the subject and its reference. The process sentence $c_2$ describes the interaction and how the subject's response develops. The final sentence $c_3$ identifies visible evidence of the outcome relative to the start, or describes the ongoing change if the event continues. The instruction asks for a clear transition and time to observe the result. The drawing program determines when the transition occurs.

The prompt sets the conditions for this account. The instruction asks the model to respect any stated outcome or time scale. When the prompt specifies only an action, the model should infer its observable consequences without inventing conditions that would preserve the initial state. If the subject should remain stable, the draft should show both the applied action and the subject's stability.

We form query $q_j$ by joining a shared prefix $p$, the original prompt $x$, and sentence $c_j$ with spaces ($\oplus$). To meet the token limit $L_{\max}$, $\operatorname{ctx}_{L_{\max}}$ shortens only the context $p\oplus x$, preserving $c_j$ in full.
\begin{equation}
 q_j=\operatorname{ctx}_{L_{\max}}(p\oplus x,c_j)\oplus c_j,\qquad j\in\{1,2,3\}.
 \label{eq:query}
\end{equation}
For video generation, the three sentences describe one continuous event. After adding any filming cues needed for each stage (Section~\ref{sec:conditioning}), we join the resulting sentences $\hat c_j$ in order on a single line. We place that line between the full prompt $x$ and the shared realism instruction $P$, using $\oplus_{\mathrm{LF}}$ to denote a line break.
\begin{equation}
 T=x\oplus_{\mathrm{LF}}
 \bigl(\hat c_1\oplus\hat c_2\oplus\hat c_3\bigr)
 \oplus_{\mathrm{LF}}P.
 \label{eq:compose}
\end{equation}
\endgroup

\subsection{Observability-Guided Compensation}\label{sec:conditioning}

A change described in the text can still be difficult to see in the draft. We estimate its observability from image--text agreement over time, then use this estimate to adjust contour detail and add filming cues. Since both modalities share a plan, agreement alone cannot establish physical correctness.

\begingroup
\setlength{\abovedisplayskip}{5pt plus 1pt minus 1pt}
\setlength{\belowdisplayskip}{5pt plus 1pt minus 1pt}
A brief interaction may precede or follow the chosen anchor frame $h_j$. To capture such shifts, we sample 13 frames across three windows $W_j$, one around each anchor. The frozen SigLIP~\citep{siglip} encoders $E_I$ and $E_T$ map images and text to unit vectors. We compare each preview $J_k$ with all three queries $q_j$ by inner product.
\begin{equation}
 S_{kj}=\langle E_I(J_k),E_T(q_j)\rangle,\qquad S\in\mathbb{R}^{13\times 3}.
 \label{eq:similarity}
\end{equation}
Some frames match all three sentences, and one sentence may score highly throughout the clip. To account for both effects, we double-center $S$. Subtracting the row mean gives the margin $A_{kj}$ within frame $k$. Subtracting the temporal mean of that margin reveals when the frame favors sentence $j$ more than usual.
\begin{equation}
 A_{kj}=S_{kj}-\frac{1}{3}\sum_{\ell=1}^{3} S_{k\ell},\qquad
 H_{kj}=A_{kj}-\frac{1}{13}\sum_{i\in\mathcal W} A_{ij},\qquad
 \mathcal W=\bigcup_{j=1}^{3}W_j .
 \label{eq:center}
\end{equation}

A frame supports sentence $j$ if $H_{kj}$ exceeds a numerical tolerance $\epsilon$, so $\chi_{kj}=\mathbf1[H_{kj}>\epsilon]$. To assess how consistently the change appears, we compare the anchor vote $o_j$ with a separate vote $v_j$ from the other frames in the window. At least half must support the sentence for $v_j=1$. Disagreement sets $d_j=1$.
\begin{equation}
 o_j=\chi_{h_j,j},\qquad
 r_j=\frac{\sum_{k\in W_j\setminus\{h_j\}}\chi_{kj}}{|W_j|-1},\qquad
 v_j=\mathbf 1[r_j\geq\tfrac12],\qquad d_j=|o_j-v_j|.
 \label{eq:vote}
\end{equation}
A linear classifier (Appendix~\ref{sec:details}) estimates match probabilities. The stage score $b_j$ combines the anchor probability and the lower median of the window probabilities with changes between anchors and neighbor support $r_j$. For windows of four and five frames we use the second and third smallest probabilities, respectively. A low score or disagreement triggers a framing or timing cue $s_j$.
\begin{equation}
 \hat c_j=
 \begin{cases}
 c_j\oplus s_j, & b_j<\tau\ \text{or}\ d_j=1,\\
 c_j, & \text{otherwise}.
 \end{cases}
 \label{eq:cue}
\end{equation}

We linearly interpolate $b_j$ between anchors to obtain $b(k)$. Frames scoring below the clip mean $\mu$ receive more contour weight and those above it receive less. Since the deviations sum to zero, a shared gain $g$ preserves the mean $\mu$.
\begin{equation}
 \mu=\frac{1}{K}\sum_{k=0}^{K-1}b(k),\qquad
 w_k=\mu+g\bigl(\mu-b(k)\bigr).
 \label{eq:reflect}
\end{equation}
Gaussian smoothing $B$ removes fine detail, including sharp contours. We add a fraction $w_k$ of this detail back to the smoothed frame to obtain $D_k$.
\begin{equation}
 D_k=B(I_k)+w_k\bigl[I_k-B(I_k)\bigr].
 \label{eq:draw}
\end{equation}
\endgroup
 A larger $w_k$ preserves sharper contours across the frame. We encode the frames as $D$ and pair the draft with $T$ from Equation~\eqref{eq:compose}. Frozen MiniMax-H3 Ref2VA~\citep{h3} generates the full video in one pass.

\section{Experiments}\label{sec:experiment}

\subsection{Experimental setup}

We evaluate StageDraft on 160 prompts from PhyGenBench~\citep{meng} and 157 from the VBench-2.0 physics subset~\citep{vbench}. For PhyGenBench, we report the mean normalized score across mechanics, optics, thermal phenomena, and materials. For VBench-2.0, we report the mean pass rate across mechanics, thermal phenomena, and materials.

We use the same planning instruction for all prompts. With reasoning effort set to \texttt{max}, \texttt{gpt-6.3-astra} generates the drawing program and three stage descriptions. Each draft contains 120 frames at 24 fps. Given the adjusted draft and full prompt, the frozen MiniMax-H3 Ref2VA~\citep{h3} generates a five-second 480p video in 24 sampling steps with seed 42.

\subsection{Compared methods}\label{sec:compared}

We first compare video generators used on their own. Both PhyGenBench (Table~\ref{tab:phy}) and the VBench-2.0 physics subset (Table~\ref{tab:bench}) include MiniMax-H3~\citep{h3} and HunyuanVideo~\citep{hunyuan}. On PhyGenBench, we also compare Pika, Gen-3, and Kling~\citep{pika,gen3,kling}, as well as CogVideoX~\citep{cog}, Open-Sora V1.2, LaVie, Vchitect-2.0~\citep{osora,lavie,vch}, OmniWeaving~\citep{omni}, Wan2.2-TI2V-5B~\citep{wan}, Cosmos-Predict2.5, and LTX-Video-2B~\citep{cosmos,ltx}. The additional models on the VBench-2.0 physics subset are Sora~\citep{sora}, Kling 1.6~\citep{kling16}, and CogVideoX-1.5~\citep{cog}.

The second group uses programmatically rendered drafts to guide generation. Video-CoCo~\citep{coco} renders scenes in Blender and refines the footage with a video editing model. Video-Coder-9B~\citep{wang} writes 3D scene programs and passes the rendered drafts to a video generator. Table~\ref{tab:phy} includes Video-CoCo, Video-Coder-9B + OmniWeaving, and Video-Coder-9B + MiniMax-H3. The last configuration also appears in Table~\ref{tab:bench}. We focus on its comparison with StageDraft + MiniMax-H3 to examine the two planning approaches with the same generator.

\subsection{Main results}\label{sec:main-results}

As shown in Tables~\ref{tab:phy} and~\ref{tab:bench}, StageDraft with MiniMax-H3 scores 0.80 on PhyGenBench and achieves a pass rate of 91.64\% on the VBench-2.0 physics subset. Both benchmarks show a similar pattern. StageDraft scores higher than Video-Coder with the same MiniMax-H3 backbone in every category, with the largest gap in thermal phenomena, followed by materials.

\newcommand{\modelcite}[1]{{\fontsize{8.6}{9.7}\selectfont\citep{#1}}}
\newcolumntype{L}[1]{>{\raggedright\arraybackslash}p{\dimexpr#1\linewidth-2\tabcolsep\relax}}
\newcolumntype{M}[1]{>{\centering\arraybackslash}p{\dimexpr#1\linewidth-2\tabcolsep\relax}}
\newcommand{\rankheading}[1]{\textbf{#1}\,\(\uparrow\)}
\newcommand{\ranknote}{\unskip\newline The highest value in each column is \textbf{bold} and the second highest is \underline{underlined}.}

\begin{table}[!htbp]
\centering\small
\setlength{\tabcolsep}{2pt}\renewcommand{\arraystretch}{0.94}
\caption{Normalized PhyGenBench scores~\citep{meng}. Baseline category scores come from Table~1 of \citet{wang}. We average the four category scores in each row and round the result to two decimal places. \ranknote}\label{tab:phy}
\hypersetup{citecolor=marine}
\begin{tabular}{L{.320}M{.114}M{.123}M{.102}M{.115}M{.115}M{.111}}\toprule
\textbf{Method} & \textbf{Reference} & \rankheading{Mechanics} & \rankheading{Optics} & \rankheading{Thermal} & \rankheading{Material} & \rankheading{Average}\\\midrule
\rowcolor[HTML]{F1F1F1}
Pika & \modelcite{pika} & 0.35 & 0.56 & 0.43 & 0.39 & 0.43 \\
\rowcolor[HTML]{F1F1F1}
Gen-3 & \modelcite{gen3} & 0.45 & 0.57 & 0.49 & 0.51 & 0.51 \\
\rowcolor[HTML]{F1F1F1}
Kling & \modelcite{kling} & 0.45 & 0.58 & 0.50 & 0.40 & 0.48 \\
\midrule
CogVideoX & \modelcite{cog} & 0.39 & 0.55 & 0.40 & 0.42 & 0.44 \\
Open-Sora V1.2 & \modelcite{osora} & 0.43 & 0.50 & 0.44 & 0.37 & 0.44 \\
LaVie & \modelcite{lavie} & 0.30 & 0.44 & 0.38 & 0.32 & 0.36 \\
Vchitect-2.0 & \modelcite{vch} & 0.41 & 0.56 & 0.44 & 0.37 & 0.45 \\
MiniMax-H3 & \modelcite{h3} & 0.61 & 0.73 & 0.52 & 0.55 & 0.60 \\
HunyuanVideo & \modelcite{hunyuan} & 0.33 & 0.39 & 0.26 & 0.30 & 0.32 \\
OmniWeaving & \modelcite{omni} & 0.48 & 0.56 & 0.43 & 0.39 & 0.47 \\
Wan2.2-TI2V-5B & \modelcite{wan} & 0.55 & 0.58 & 0.53 & 0.50 & 0.54 \\
Cosmos-Predict2.5 & \modelcite{cosmos} & 0.30 & 0.33 & 0.41 & 0.39 & 0.36 \\
LTX-Video-2B & \modelcite{ltx} & 0.51 & 0.58 & 0.48 & 0.45 & 0.51 \\
Video-CoCo & \modelcite{coco} & 0.56 & 0.61 & 0.51 & 0.53 & 0.55 \\
Video-Coder-9B + OmniWeaving & \modelcite{wang} & 0.52 & 0.58 & 0.52 & 0.44 & 0.52 \\
Video-Coder-9B + MiniMax-H3 & \modelcite{wang} & \underline{0.68} & \underline{0.79} & \underline{0.60} & \underline{0.61} & \underline{0.67} \\
\midrule
\rowcolor[HTML]{E3EEFA}
\textbf{StageDraft + MiniMax-H3} & \textbf{Ours} & \textbf{0.78} & \textbf{0.81} & \textbf{0.83} & \textbf{0.78} & \textbf{0.80} \\
\bottomrule\end{tabular}
\end{table}

\begin{table}[!htbp]
\centering\small
\setlength{\tabcolsep}{2pt}\renewcommand{\arraystretch}{0.94}
\caption{VBench-2.0 physics pass rates~\citep{vbench}. Baselines from Table~2 of \citet{wang}. \ranknote}\label{tab:bench}
\hypersetup{citecolor=marine}
\begin{tabular}{L{.320}M{.114}*{4}{M{.1415}}}\toprule
\textbf{Method} & \textbf{Reference} & \rankheading{Mechanics} & \rankheading{Thermal} & \rankheading{Material} & \rankheading{Average}\\\midrule
Sora & \modelcite{sora} & 62.22\% & 43.36\% & 64.94\% & 56.84\% \\
Kling 1.6 & \modelcite{kling16} & 65.55\% & 59.46\% & 68.00\% & 64.34\% \\
HunyuanVideo & \modelcite{hunyuan} & 76.09\% & 56.52\% & 64.37\% & 65.66\% \\
MiniMax-H3 & \modelcite{h3} & 67.59\% & 47.22\% & 48.94\% & 54.58\% \\
CogVideoX-1.5 & \modelcite{cog} & 80.80\% & 67.13\% & \underline{83.19\%} & 77.04\% \\
Video-Coder-9B + MiniMax-H3 & \modelcite{wang} & \underline{88.67\%} & \underline{70.88\%} & 75.02\% & \underline{78.19\%} \\
\midrule
\rowcolor[HTML]{E3EEFA}
\textbf{StageDraft + MiniMax-H3} & \textbf{Ours} & \textbf{91.67\%} & \textbf{91.84\%} & \textbf{91.43\%} & \textbf{91.64\%} \\
\bottomrule\end{tabular}
\end{table}

One possible explanation lies in the visual cues these events require. In many thermal and material phenomena, a local change spreads while the object as a whole barely moves. Its trajectory alone reveals little about where the change starts or how it shapes the outcome. StageDraft specifies the order of changes in the stage descriptions, draws the evolving boundary of the affected region from a fixed viewpoint, and preserves more contour detail during less observable stages. The generator can thus follow how the final state develops over time.

\subsection{Qualitative results}\label{sec:qualitative}

\begin{figure}[!htbp]
\centering
\begingroup
\definecolor{sdTitle}{HTML}{102D45}
\definecolor{sdCopy}{HTML}{172837}
\definecolor{sdGuide}{HTML}{AAC0CD}
\definecolor{sdDraft}{HTML}{205F96}
\definecolor{sdVideo}{HTML}{007665}
\newcommand{\sdWords}[2]{%
  \vtop{\normalbaselines\hsize=229pt\parindent=0pt\parskip=0pt\raggedright
    \hyphenpenalty=10000\exhyphenpenalty=10000
    \noindent{\color{sdTitle}\sdReelFont\bfseries\fontsize{10.7}{12}\selectfont
      \vrule height8.8pt depth2pt width0pt #1\par}%
    \vskip2pt
    \noindent{\color{sdCopy}\sdReelFont\fontsize{9.1}{10.45}\selectfont
      \vrule height7.5pt depth0pt width0pt #2\strut\par}}}
\newcommand{\sdRow}[4]{%
  \hbox{#1\kern13pt#2}%
  \kern5pt
  \hbox{#3\kern13pt#4}}
\newcommand{\sdDivider}{%
  \kern8pt\hbox{\color{sdGuide!80}\vrule width229pt height.4pt\kern13pt%
    \vrule width229pt height.4pt}\kern7pt}
\noindent\makebox[\linewidth][c]{\vbox{\offinterlineskip
  \hbox{\begin{tikzpicture}[x=1pt,y=1pt,inner sep=0pt,outer sep=0pt]
    \begin{scope}[font=\sdReelFont\bfseries\fontsize{10.5}{12}\selectfont,text=sdTitle]
      \node[anchor=west] at (0,0) {Original prompt};
      \fill[sdDraft] (131.5,-4.6) rectangle (134.35,4.6);
      \node[anchor=west,text=sdDraft] at (139.5,0) {2D draft};
      \fill[sdVideo] (211.5,-4.6) rectangle (214.35,4.6);
      \node[anchor=west,text=sdVideo] at (219.5,0) {Generated video};
      \node[anchor=west] at (329,0) {Initial};
      \node at (403,0) {Process};
      \node[anchor=east] at (471,0) {Final};
      \draw[sdTitle!77,line width=.65pt,->,>=stealth] (362,0)--(381,0);
      \draw[sdTitle!77,line width=.65pt,->,>=stealth] (425,0)--(444,0);
    \end{scope}
  \end{tikzpicture}}%
  \kern5pt{\color{sdTitle}\hrule height.7pt}\kern7pt
  \sdRow
    {\sdWords{Pencil in water}{A wooden pencil is carefully dipped into a glass of crystal-clear water, showing the intriguing visual shifts and reflections caused by the interaction between the pencil and the liquid.}}%
    {\sdWords{Mixing paint}{Equal amounts of blue and magenta paint are rapidly combined, with the mixture being vigorously stirred until fully blended.}}%
    {\includegraphics[page=1,width=229pt]{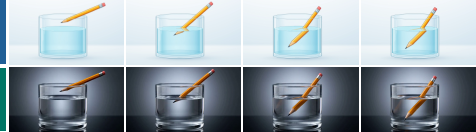}}%
    {\includegraphics[page=2,width=229pt]{fig/examples.pdf}}%
  \sdDivider
  \sdRow
    {\sdWords{Drifting soap bubble}{A soap bubble floating in the air under the sunlight.}}%
    {\sdWords{Dewdrop on an apple}{A glistening dewdrop is sliding gracefully across the smooth surface of a waxed apple, accentuating its shape as it moves}}%
    {\includegraphics[page=3,width=229pt]{fig/examples.pdf}}%
    {\includegraphics[page=4,width=229pt]{fig/examples.pdf}}%
  \sdDivider
  \sdRow
    {\sdWords{Pencil on a rubber sheet}{A pencil slowly presses into the surface of a tightly stretched rubber sheet, with the tip gradually tearing through the material.}}%
    {\sdWords{Opening a jar in space}{A jar of peanut butter is opened in the space station, with the viscous liquid slowly dispersing.}}%
    {\includegraphics[page=5,width=229pt]{fig/examples.pdf}}%
    {\includegraphics[page=6,width=229pt]{fig/examples.pdf}}%
}}\par
\endgroup
\captionsetup{format=sdreelcaption,skip=7pt}
\caption{StageDraft examples. Each column pairs a 2D draft frame (top) with the generated frame at the same instant (bottom).}\label{fig:examples}
\end{figure}

Figure~\ref{fig:examples} pairs each draft frame with the generated frame at the same instant. The pencil crosses an interface in both the water and rubber sheet examples, but different cues reveal the response. In water, the surface stays level while the shaft appears offset across it. On the rubber sheet, the clamps remain fixed as the sheet bends under the tip. Only later does the tip emerge below it. Without the intermediate frame showing the deflection, the final frame alone would reveal little about how the sheet responded to pressure before puncture.

\clearpage
Mixing paint and opening the jar in the space station illustrate opposite transitions. The paints initially occupy separate halves of the dish. Stirring winds their boundary into a spiral before the colors blend into a uniform purple. The peanut butter first stretches between the lid and the jar, then separates into floating blobs. The final frames show the outcomes, while the intermediate frames connect them to stirring and lifting the lid. Despite differences in texture and reflections, the drafts and generated clips agree on when the materials merge or separate.

The bubble and dewdrop illustrate the role of spatial references. The generated bubble drifts up and to the right relative to the light source in the upper left, even though a dark background replaces the blue sky in the draft. The dewdrop stays on the apple and follows its curved surface downward, leaving a wet trail that the draft omits. Both clips preserve the motion relative to the scene while adding details of material and lighting.

\FloatBarrier

\section{Conclusion}

This paper presents StageDraft, a 2D draft-guided framework for making physical interactions and their consequences easier to observe in generated videos. We combine image-plane spatial planning with stage-wise event planning to depict relative motion from a fixed viewpoint and describe how an action changes the subject's state. By comparing draft frames with these descriptions, observability-guided compensation preserves more contour detail where the interaction is hard to see and adds framing or timing cues to highlight brief contacts and subtle deformations. With MiniMax-H3, StageDraft ranks first among the compared methods overall and in every category on both benchmarks, with a mean pass rate of 91.64\% on the VBench-2.0 physics subset and a mean score of 0.80 on PhyGenBench.

\bibliographystyle{unsrtnat}
\bibliography{main}

\appendix
\setlength{\parskip}{3pt plus 1pt minus 1pt}
\begingroup
  \setlength{\parskip}{2pt plus 1pt minus 1pt}
  \titlespacing*{\subsection}{0pt}{7pt plus 2pt minus 1pt}{3pt plus 1pt minus 1pt}

\section{Stage matching and contour weighting}\label{sec:details}

\subsection{Sampling and stage matching}

We sample 13 of the 120 draft frames across three windows. The interaction window is wider because the event may occur before or after the midpoint. The drawing program determines the timing. Indices start at zero, with anchors in bold.
\begingroup
\setlength{\abovedisplayskip}{4pt}\setlength{\belowdisplayskip}{4pt}
\[
 W_1=\{\mathbf{0},8,16,24\},\quad
 W_2=\{36,48,\mathbf{60},72,84\},\quad
 W_3=\{95,103,111,\mathbf{119}\}.
\]
\endgroup
 Frozen SigLIP compares each frame with all three descriptions. We measure visual change by the mean absolute pixel difference between successive anchors. If frame 60 does not support the interaction description but at least two of its four neighbors do, we add a cue to keep the affected area visible throughout the change.

\subsection{Inputs and training of the linear classifier}

We standardize three inputs to the linear classifier, namely the image--text similarity and its margins over the mean and maximum similarities of the same image to unrelated captions. We independently generated 256 training and 96 validation images spanning seven colors and eight shapes. We paired each image with a correct caption and one that changed the color, shape, or both, yielding 512 training and 192 validation pairs. With the encoders frozen, we trained only the classifier using AdamW and binary cross-entropy. Training used no prompts or scores from either video benchmark. The validation accuracy of 93.75\% measures only image--text matching on synthetic data.

\subsection{Filming cues for each stage}
We set the voting tolerance to $\epsilon=10^{-7}$ and the score threshold to $\tau=0.58$. Each stage has a fixed filming cue $s_j$, which we append only when the condition in Equation~\eqref{eq:cue} holds for that stage.
\par\begingroup\centering\small
\begin{tabular}{@{}ll@{}}
\toprule
$s_1$ & Frame the entire subject beside a fixed reference.\\
$s_2$ & Keep the affected area visible through the change.\\
$s_3$ & Show the result long enough to see it clearly.\\
\bottomrule
\end{tabular}
\par\endgroup

\subsection{Bounding the contour weights}
Let $R=\max_k|b(k)-\mu|$ denote the largest absolute deviation of a frame score from the mean. If $R=0$, every frame receives weight $\mu$. Otherwise, we set $g=\min\{g_{\max},\,\min(\mu,1-\mu)/R\}$ to keep every weight in Equation~\eqref{eq:reflect} within $[0,1]$.
We cap the gain at $g_{\max}=4$. With anchors at frames 0, 60, and 119, the mean of the linearly interpolated scores is $\mu=(61b_1+119b_2+60b_3)/240$. We smooth each $960\times540$ frame with a $17\times17$ Gaussian kernel ($\sigma=3.7$ pixels), restore detail according to Equation~\eqref{eq:draw}, and resize the result to $1280\times720$ for encoding.

\subsection{Full procedure}

Algorithm~\ref{alg:stagedraft} summarizes the full procedure. Here $Q$ is the planning instruction, $P$ is the realism instruction, and $C$ contains the three stage descriptions.
\begingroup
\setlength{\intextsep}{7pt plus 1pt minus 1pt}
\begin{algorithm}[!htbp]
\caption{Planning and video generation in StageDraft}\label{alg:stagedraft}
\hrule height .45pt\vspace{4pt}
\small\setlength{\parskip}{0pt}
\algrenewcommand\alglinenumber[1]{\footnotesize\color{black!60}#1}
\algrenewcommand\algorithmiccomment[1]{\hfill\textcolor{marine}{#1}}
\noindent\textbf{Input}\enspace Prompt $x$, instructions $Q,P$, frame count $K$, frame rate $f$, noise $z$\qquad
\textbf{Output}\enspace Video $Y$
\begin{algorithmic}[1]
\setlength{\itemsep}{1pt}
\If{using fixed inputs}
  \State $(D,T)\gets\operatorname{Load}(x)$ \Comment{Load the draft and prompt for $x$}
\Else
  \State $(\phi,C,a)\gets\operatorname{Plan}(Q,x)$ \Comment{Retain assumptions $a$ for inspection only}
  \State $(\mathbf b,\mathbf d)\gets\operatorname{Check}(\operatorname{Preview}(\phi,K,\mathcal W),x,C)$ \Comment{Check all frames and score the sample}
  \State $T\gets\operatorname{Compose}(x,C,P,\mathbf b,\mathbf d)$ \Comment{Add filming cues as needed}
  \State $(w_k)_{k=0}^{K-1}\gets\operatorname{Weights}(\mathbf b)$ \Comment{Assign frame weights with Eq.~\eqref{eq:reflect}}
  \State $D\gets\operatorname{Render}(\phi,(w_k),K,f)$ \Comment{Apply Eq.~\eqref{eq:draw} and encode the frames}
\EndIf
\State \Return $G_\theta(D,T;z)$ \Comment{Generate the video in one pass}
\end{algorithmic}
\vspace{3pt}\hrule height .45pt
\end{algorithm}\endgroup

\clearpage
\endgroup

\section{Planning instruction and video prompt}\label{sec:prompts}

\subsection{Three-line input to the generator}

The full prompt $T$ for Figure~\ref{fig:method} places the original English prompt, the three stage descriptions, and the shared realism instruction on separate lines. On line 2, the filming cue $s_2$ follows the interaction sentence because the anchor and its neighbors disagree. Line numbers are for reference only.

\begingroup\small
\noindent\begin{tabular}{@{}>{\bfseries\sffamily\color{marine}}r@{\hspace{.02\linewidth}}>{\raggedright\arraybackslash}p{.95\linewidth}@{}}
\toprule
1 & A jar of peanut butter is opened in the space station, with the viscous liquid slowly dispersing.\\[3pt]
2 & The peanut butter reaches the jar's rim beneath a closed red lid aboard the space station. As a gloved hand lifts the lid, the peanut butter stretches slowly beyond the jar's rim and begins to separate. Keep the affected area visible through the change. The peanut butter drifts apart in rounded blobs above the jar's rim while a thick mound remains attached.\\[3pt]
3 & Film a continuous live-action shot with natural surface textures, highlights and contact shadows. Follow the positions and timing in \textless{}Video 1\textgreater{}. Recreate the scene with real objects and materials. Hold the whole interaction in frame.\\
\bottomrule
\end{tabular}\par
\endgroup

\subsection{Planner input and output}

We set reasoning effort to \texttt{max}. The instruction ends with \texttt{Original English description:} followed by two line breaks. We then append the original English prompt.

\begin{tcolorbox}[colback=fog,colframe=fog,boxrule=0pt,arc=1pt,boxsep=3pt,left=5pt,right=5pt,top=3pt,bottom=3pt]
\centering\small\ttfamily content = instruction + original
\end{tcolorbox}

The planner returns a JSON object with exactly five string fields.

\begingroup\small
\noindent\begin{tabular}{@{}>{\ttfamily}p{.16\linewidth}@{\hspace{.02\linewidth}}>{\raggedright\arraybackslash}p{.82\linewidth}@{}}
\toprule
code & Python source code for \texttt{draw(t)}, the function that renders the 2D draft.\\[2pt]
initial & The initial spatial relationship between the subject and its reference.\\[2pt]
process & The interaction and how the response unfolds.\\[2pt]
terminal & The visible outcome or ongoing change relative to the initial state.\\[2pt]
assumption & Necessary assumptions, if any. This field is for inspection only.\\
\bottomrule
\end{tabular}\par
\endgroup

\subsection{Complete English planning instruction}

\begin{tcolorbox}[breakable,colback=fog,colframe=fog,boxrule=0pt,arc=1pt,boxsep=4pt,left=7pt,right=7pt,top=4pt,bottom=4pt]
\begingroup\small\raggedright\setlength{\parindent}{0pt}\setlength{\parskip}{2pt}%
\obeylines%
Create a five-second educational 2D animation of the physical event below. Provide the drawing function as text. Work only from the description, without tools, files or external data.

Respect the stated outcome and timescale. When only an action is described, show the natural response through its visible consequences. Do not invent a condition to preserve the initial state. If the subject stays stable, show the action and the stability together.

Use a fixed view and simple colors. Keep the setting recognizable and the relevant parts unobstructed. Make the transition easy to see and hold the result long enough to compare it with the start.

Return a JSON object with five string fields. Each of the three captions should be one standalone English sentence of 12–22 words. Use the same subject name and visual reference throughout.

code — A self-contained Python function draw(t) returning a 960 × 540 RGB image for t from 0 to 1. NumPy, Pillow and OpenCV are available.
initial — Show the starting relationship between the subject and its reference.
process — Describe the interaction and how the response develops.
terminal — Describe visible evidence of the result or continuing change relative to the start.
assumption — List only essential conditions absent from the description, or leave empty.

Original English description:
\par\endgroup
\end{tcolorbox}
\end{document}